\documentclass[conference]{IEEEtran}
\usepackage{times}

\usepackage[numbers]{natbib}
\usepackage{multicol}
\usepackage[bookmarks=true]{hyperref} 

\IEEEoverridecommandlockouts
\usepackage{nccmath,amsmath,amssymb,amsfonts}
\usepackage{algorithm}
\usepackage{algpseudocode}
\usepackage{graphicx}
\usepackage{textcomp}
\usepackage{comment}
\usepackage{lipsum}                     
\usepackage{xargs}                      
\usepackage[dvipsnames,table]{xcolor}  
\usepackage[colorinlistoftodos,prependcaption,textsize=tiny]{todonotes}
\usepackage{array}
\usepackage{caption}
\usepackage{float}
\usepackage{multirow}
\usepackage{booktabs,longtable}
\def\BibTeX{{\rm B\kern-.05em{\sc i\kern-.025em b}\kern-.08em
    T\kern-.1667em\lower.7ex\hbox{E}\kern-.125emX}}

\usepackage{xspace}
\usepackage{hyperref}

\newcommand{\algname}{Vec-DESPOT\xspace}

\renewcommand{\eqref}[1]{(\ref{#1})}

\usepackage{etoolbox}
\newtoggle{final}
\definecolor{darkred}{rgb}{0.6 0 0}
\definecolor{black}{rgb}{0 0 0}
\definecolor{methodblue}{RGB}{225,239,250}

\usepackage{fontawesome}

\usepackage{graphicx}
\usepackage{caption}
\usepackage{subcaption}
\usepackage{float}
\usepackage{wrapfig}
\usepackage[export]{adjustbox}
\usepackage{xparse}
\usepackage{booktabs}
\usepackage{calc}
\usepackage{pgfkeys}

\makeatletter
\def\maxwidth#1{\ifdim\Gin@nat@width>#1 #1\else\Gin@nat@width\fi}
\makeatother

\usepackage{caption}

\NewDocumentCommand{\insertFigure}{O{ht!} O{0.8\linewidth} m m m O{}}{
    \begin{figure}[#1]
        \centering
        \includegraphics[width=#2, #6]{#3}
        \caption{#4}
        \label{#5}
    \end{figure}
}

\NewDocumentCommand{\wideFigure}{O{ht!} O{0.9\textwidth} m m m O{}}{
    \begin{figure*}[#1]
        \centering
        \includegraphics[width=#2, #6]{#3}
        \caption{#4}
        \label{#5}
    \end{figure*}
}

\pgfkeys{
 /fourgrid/.is family, /fourgrid,
 maincaption/.store in = \fMainCap,
 label/.store in       = \fLabel,
 imgA/.store in        = \fImgA,
 imgB/.store in        = \fImgB,
 imgC/.store in        = \fImgC,
 imgD/.store in        = \fImgD,
 capA/.store in        = \fCapA,
 capB/.store in        = \fCapB,
 capC/.store in        = \fCapC,
 capD/.store in        = \fCapD,
}

\graphicspath{{figures/}}

\begin{document}

\title{\algname: Vectorized Belief-Tree Search on CPUs for Online POMDP Planning \\

}


\author{
    \IEEEauthorblockN{
        Xuanjin Jin\IEEEauthorrefmark{1}\IEEEauthorrefmark{2}, 
        Wenjing Tang\IEEEauthorrefmark{1}\IEEEauthorrefmark{2},
        Panpan Cai\IEEEauthorrefmark{1}\IEEEauthorrefmark{2}
    }

    \IEEEauthorblockA{
        \IEEEauthorrefmark{1}Shanghai Jiao Tong University, 
        \{xuanjin.jin, applesoup, cai\_panpan\}@sjtu.edu.cn
    }

    \IEEEauthorblockA{
        \IEEEauthorrefmark{2}Shanghai Innovation Institute
    }
}


\maketitle

\begin{abstract}
Partially observable Markov decision processes (POMDPs) let robots plan under a wide range of real-world uncertainties, including action failures and perception errors. However, online search is expensive.
We present \algname, a parallel CPU planner that applies single instruction, multiple data (SIMD) vectorization to full, closed-loop POMDP planning, supporting both numerical and symbolic POMDPs. It stores beliefs in a structure-of-arrays layout and vectorizes model simulation across sampled scenarios. For symbolic models, it packs states and observations into machine words and evaluates transitions and observations with bitwise operations. It combines multi-threaded search of a shared belief tree with dynamically batched, vectorized leaf rollouts.
We evaluate \algname on classical numerical benchmarks, table-top tasks modeled from real robot execution videos, and long-horizon household tasks over house-scale scene graphs. \algname achieves near-$100\%$ success with $0.1$\,s of planning per decision and substantially outperforms strong parallel planners in discounted return.
On large-scale household tasks, \algname achieves up to $789.7\times$ the tree construction throughput of sequential DESPOT, and its discounted return at $0.1$\,s exceeds that of DESPOT at $10$\,s.
\algname substantially outperforms Vec-QMDP, the closest prior work, on tasks that require active information gathering.
\end{abstract}


\IEEEpeerreviewmaketitle

\section{Introduction}

Partial observability---arising from action failures, sensor noise, perception errors, and hidden factors---is ubiquitous in real-world robotics.
For instance, in table-top manipulation, objects may be occluded inside closed containers, the contents of open vessels such as cups or bowls may be invisible from an oblique viewpoint, and object attributes can be misclassified under poor viewing angles.
Meanwhile, low-level actions executed by learned visuomotor policies, such as vision-language-action (VLA) models~\cite{zitkovich2023rt2,kim2025openvla} and world-action models (WAMs)~\cite{ye2026worldaction}, can fail unpredictably,  causing unexpected state transitions.

Partially Observable Markov Decision Processes (POMDPs)~\cite{kaelbling1998planning} provide a principled framework for optimal planning under such uncertainty.
However, online POMDP planning is computationally demanding because the number of action--observation histories grows exponentially with the planning horizon $H$.
Parallelization offers a path toward real-time POMDP planning. 
CPU multithreading alone yields limited speedup, while GPU~\cite{lee2016massively} and hybrid CPU--GPU planners~\cite{cai2021hyp, garg2019despot} can require substantial engineering effort to port transition and observation models to CUDA kernels.
Single Instruction, Multiple Data (SIMD) vectorization can accelerate existing CPU models.
Vec-QMDP~\cite{jin2026vec} combines SIMD with multithreading, but its QMDP assumption of full observability after the first action~\cite{littman1995learning} limits planning for active information gathering.

We hypothesize that combining thread-level and data-level parallelism can make full, closed-loop POMDP planning computationally practical on CPUs under tight planning budgets.
To test this hypothesis, we present \algname, a parallel POMDP planner that extends CPU vectorization to shared belief-tree search.
\algname supports both numerical POMDPs, such as RockSample, and symbolic POMDPs specified in Partially Observable PDDL (PO-PDDL)~\cite{tang2026po}.
To vectorize model simulation, \algname stores beliefs in a structure-of-arrays (SoA) layout and vectorizes the step function across sampled states within a belief.
For symbolic POMDPs, it also exploits bit-level parallelism. It packs grounded predicate and observable assignments into 64-bit words, removes invariant predicates from the search state, and uses bitwise operations for precondition checking, effect application, and observation rule aggregation.
Using this model, \algname performs multi-threaded search over a shared belief tree.
At leaf nodes, it performs vectorized rollouts, dynamically batching belief SoAs to improve SIMD lane utilization.

We evaluate \algname on classical numerical benchmarks such as RockSample, symbolic table-top tasks modeled from real robot execution videos~\cite{tang2026po}, and symbolic long-horizon household tasks over house-scale scene graphs~\cite{liu2026tgpo}.
\algname achieves up to $789.7\times$ the tree construction throughput of sequential DESPOT, measured in scenario edges per millisecond.
With just $0.1$\,s per decision, it achieves near-$100\%$ success across all three suites.
\algname matches DESPOT's discounted return using about $1/26$ and $1/60$ of the planning time on numerical and table-top tasks, respectively, and exceeds its household return using $1/100$ of the time.
On household tasks, \algname maintains near-$100\%$ success, whereas Vec-QMDP shows no consistent improvement with longer planning budgets, highlighting that full POMDP planning improves decisions beyond search acceleration by reasoning about future observations.

\section{Background and Related Work}

\subsection{Online POMDP Planning}
A Partially Observable Markov Decision Process (POMDP)~\cite{kaelbling1998planning} is formally defined as a tuple $\langle b_0, \mathcal{S}, \mathcal{A}, \mathcal{O}, T, M, R, \gamma \rangle$, where $\mathcal{S}$, $\mathcal{A}$, and $\mathcal{O}$ denote the state, action, and observation spaces, respectively, and $b_0$ is the initial belief (a probability distribution over $\mathcal{S}$).
At each step, taking action $a \in \mathcal{A}$ in state $s \in \mathcal{S}$ transitions the environment to $s' \in \mathcal{S}$ according to the transition function $T(s, a, s') = P(s' \mid s, a)$, emits an observation $o \in \mathcal{O}$ via the observation model $M(s', a, o) = P(o \mid s', a)$, and yields an immediate reward $R(s, a, s')$.

At time $t$, an online planner uses belief-tree search~\cite{littman1995learning,silver2010pomcp,ye_despot_2017,kurniawati2016abt} from the current belief $b_t$ to select the first action $a_t$ of a policy that maximizes the discounted return:
\begin{equation}
\label{eq:discounted_reward}
J(\pi;b_t) =
\mathbb{E}_{\pi,b_t}\!\left[
  \sum_{k=0}^{\infty} \gamma^k
  R(s_{t+k},a_{t+k},s_{t+k+1})
\right],
\end{equation}
where $\gamma \in [0,1)$ is the discount factor and the expectation is over trajectories induced by policy $\pi$ from $s_t \sim b_t$.
After executing $a_t$ and receiving observation $o_t$, it applies Bayesian filtering~\cite{kaelbling1998planning} to compute the next belief:
\begin{equation}
b_{t+1}(s') = \eta_t M(s', a_t, o_t)
    \sum_{s \in \mathcal{S}} T(s, a_t, s') b_t(s),
\end{equation}
where $\eta_t = 1/P(o_t \mid b_t, a_t)$ normalizes the posterior.

\subsection{PO-PDDL}
Partially Observable PDDL (PO-PDDL)~\cite{tang2026po} extends Probabilistic PDDL (P-PDDL) to model partially observable symbolic domains.
PO-PDDL instantiates lifted predicates, observables, stochastic action schemas, and observation rules with domain objects to define a symbolic POMDP.
A world state $s \in \mathcal{S}$ assigns truth values to all grounded predicates, while an observation $o \in \mathcal{O}$ is a noisy partial assignment over grounded observables.
A grounded action $a \in \mathcal{A}$ is legal when its precondition holds in $s$. Given $s$ and $a$, the stochastic action schema specifies the probabilities for the transition model $T$ by assigning a probability to each pair of add and delete effect sets. Applying the corresponding effects to $s$ yields the successor state $s'$.
Each observation rule whose condition holds in $s'$ specifies a probability distribution over all possible outcomes for a subset of observables. The observation rules applicable in $s'$ collectively define the observation distribution $M(s',a,\cdot)$.
The reward function $R(s,a,s')$ assigns action costs and terminal rewards, with goal conditions typically specified as partial state assignments.

\subsection{DESPOT and Model Determinization}
DESPOT~\cite{ye_despot_2017} approximates a belief $b$ using a set of $K$ determinized scenarios $\Phi = \{\varphi_i\}_{i=1}^{K}$.
Each scenario $\varphi_i = (s_0^i, \psi_1^i, \psi_2^i, \ldots, \psi_H^i)$ pairs an initial state $s_0^i \sim b$ with a fixed sequence of random seeds $\psi_1^i, \ldots, \psi_H^i$ across the search horizon $H$, determinizing all future stochastic transitions and observations.
Using $\psi_d^i$ at depth $d$, the transition model $T$, observation model $M$, and reward function $R$ are compiled into a single deterministic step function 
$(s'^i, o^i, r^i, \text{done}^i) = G(s^i, a, \psi_d^i)$,
where $\text{done}^i \in \{0, 1\}$ indicates whether scenario $i$ reaches a terminal state. DESPOT builds a sparse belief tree by branching on observations encountered in the sampled scenarios.
To guide anytime heuristic search toward promising actions and high-uncertainty branches, DESPOT maintains lower and upper value bounds $L(b,a)$ and $U(b,a)$ for each action $a \in \mathcal{A}(b)$ at belief node $b$, with node-level bounds $L(b) = \max_{a \in \mathcal{A}(b)} L(b,a)$ and $U(b) = \max_{a \in \mathcal{A}(b)} U(b,a)$.
Search iteratively expands nodes and backs up these bounds to narrow the value uncertainty at the root.

\subsection{Parallel POMDP Planning}
CPU-only approaches parallelize Monte Carlo tree search (MCTS)~\cite{chaslot2008parallel} using multiple threads, as in parallel POMCP~\cite{basu2021parallelizing}.
GPU-based planners exploit data parallelism in Monte Carlo value iteration~\cite{lee2016massively} or vectorized belief-tree search and backups~\cite{hoerger2026vectorized}.
The hybrid HyP-DESPOT planner~\cite{cai2021hyp} combines multi-threaded CPU tree search with GPU-parallel leaf rollouts. DESPOT-Alpha~\cite{garg2019despot} extends this hybrid approach with sub-policy sharing for large observation spaces.

VAMP~\cite{thomason2024motions} introduced SIMD vectorization for sampling-based motion planning. In POMDP planning, ROP-RaS3~\cite{liang2024scaling} uses SIMD to accelerate macro-action generation, while Vec-QMDP~\cite{jin2026vec}, the closest prior work, combines CPU multithreading and SIMD across its search pipeline. Vec-QMDP estimates future value under the QMDP approximation, assuming full observability after the first action to enable independent scenario-wise MCTS.

\algname realizes full POMDP planning and parallelizes a single DESPOT belief tree. This lets it evaluate actions whose observations can improve later decisions and extends CPU-vectorized planning from autonomous driving to both numerical and symbolic POMDPs. Observation branching splits scenarios into uneven groups, making SIMD lane utilization a central challenge.

\wideFigure[t!][\textwidth]{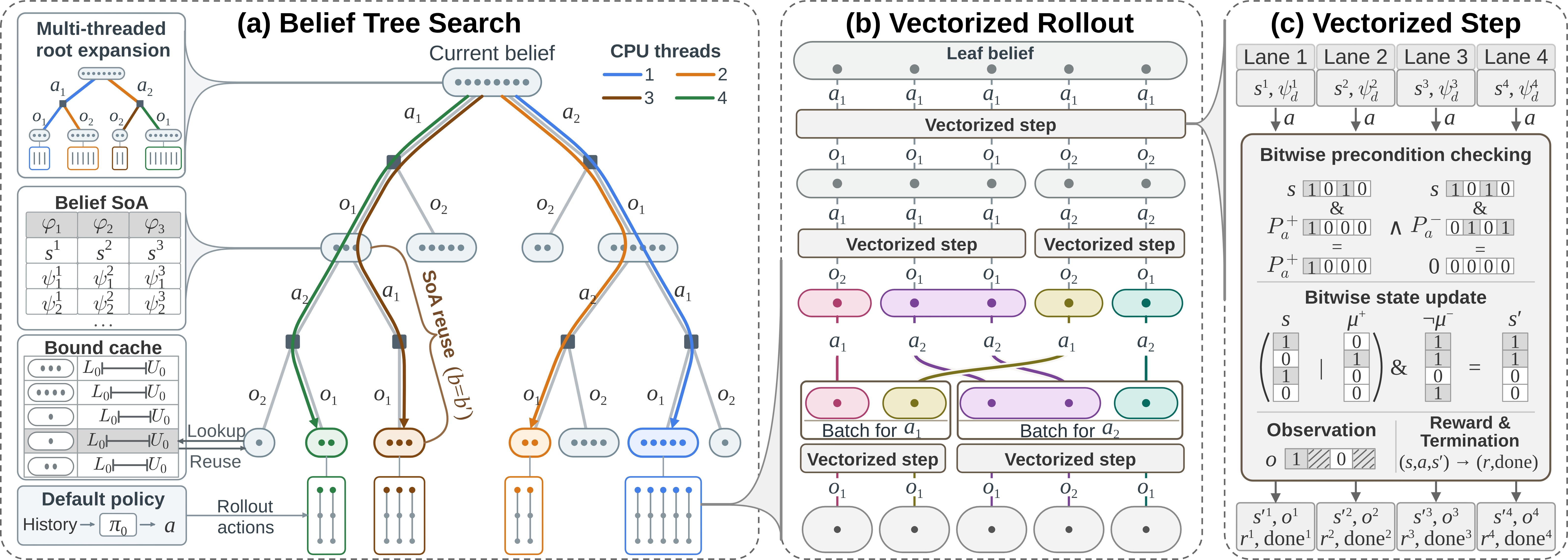}
{\textbf{Overview of \algname.}
(a) \textbf{Belief-tree search:} CPU threads parallelize root expansion and traverse a shared belief SoA tree, reusing unchanged parent SoAs ($b=b'$) and cached initial bounds $(L_0,U_0)$.
(b) \textbf{Vectorized rollout:}
Scenarios from nodes selecting the same default-policy
action are batched for a vectorized step, with
nonterminal successors repartitioned by originating
node and observation.
(c) \textbf{Vectorized step:} SIMD lanes concurrently simulate scenarios under a shared action, using bitwise operations for symbolic models.
}
{fig:overview}

\section{Vectorized DESPOT}
\label{sec:method}

\algname combines multi-threaded belief-tree search with vectorized model simulation and leaf-node rollouts for large-scale online POMDP planning.

\subsection{Vectorized POMDP Model}
\label{sec:vec_model}

To accelerate POMDP model simulation on CPUs, we vectorize the belief representation and the deterministic step function across scenarios, and further exploit bit-level parallelism within each scenario for symbolic POMDPs.

\paragraph{Belief Vectorization}
We store every belief in the search tree in a structure-of-arrays (SoA) layout—a single container structure whose fields are contiguous arrays rather than arrays of individual scenario objects. Specifically, each state variable (e.g., coordinates in numerical models) across all scenarios in the belief is stored in a contiguous array, as is the random seed array $\{\psi_d^i\}$ at each step.

\paragraph{Step Function Vectorization}
As illustrated in Fig.~\ref{fig:overview}(c), the deterministic step function is implemented using Single Instruction, Multiple Data (SIMD) instructions. Given a belief SoA and an action $a$, each SIMD lane processes one scenario—corresponding to a fixed index across all contiguous arrays—executing transition, observation, and reward computations concurrently across lanes.

\paragraph{Bi-Level Vectorization for Symbolic POMDPs}
For PO-PDDL models, we introduce a bi-level vectorization scheme that combines vectorization across scenarios with bit-level vectorization across grounded predicates within each state (Fig.~\ref{fig:overview}(c)):
\begin{itemize}
    \item \emph{Symbolic state vectorization:} Each grounded predicate's truth value is stored as a single bit, packing a state with $N_p$ predicates into $n_{\mathrm{word}} = \lceil N_p / 64 \rceil$ 64-bit words. Across scenarios, corresponding words are loaded into SIMD lanes so that each 256-bit AVX2 bitwise instruction operates on 4 scenarios simultaneously, iterating over all $n_{\mathrm{word}}$ words.
    \item \emph{Symbolic state compression:} Before search, we identify grounded predicates whose truth values never change by iteratively propagating reachable truth values from the initial belief support across all actions. During propagation, a Boolean expression represented as a directed acyclic graph (DAG)~\cite{biere1999symbolic} evaluates whether action preconditions and effect conditions can hold. Invariant predicates are folded into constants or pruned, reducing $N_p$.
    \item \emph{Symbolic observation vectorization:} Observations are similarly packed into 64-bit words, using one bit per grounded observable.
    \item \emph{Transition model vectorization:} Action preconditions are encoded as positive and negative
    bitmasks $P_a^+$ and $P_a^-$, specifying predicates that
    must hold true and false, respectively. Action $a$ is
    applicable in state $s$ if and only if
    \begin{equation}
    \bigl((s \mathbin{\&} P_a^+) = P_a^+\bigr) \land \bigl((s \mathbin{\&} P_a^-) = 0\bigr).
    \end{equation}
    Determinized add and delete effects are encoded as bitmasks $\mu^+(s,a,\psi)$ and $\mu^-(s,a,\psi)$, with $\psi$ selecting the effect realization:
    \begin{equation}
    s' = \bigl(s \mathbin{|} \mu^+(s, a, \psi)\bigr) \mathbin{\&} \neg \mu^-(s, a, \psi).
    \end{equation}
    Tests must hold for all words; updates are word-wise.
    \item \emph{Observation model vectorization:} 
    The condition of each observation rule $i$ is evaluated on $s'$ using the same bitwise mask test $\bigl((s' \mathbin{\&} P_i^+) = P_i^+\bigr) \land \bigl((s' \mathbin{\&} P_i^-) = 0\bigr)$. Every activated rule $i$ provides an observable coverage mask $m_i$ and a pre-masked outcome bit vector $z_i$ selected by $\psi$. Starting from an all-zero observation bit vector $z$, each activated rule updates it as follows:
    \begin{equation}
    z \leftarrow (z \mathbin{\&} \neg m_i) \mathbin{|} z_i.
    \end{equation}
\end{itemize}

\subsection{Multi-Threaded Belief-Tree Search}
\label{sec:tree_search}
At the start of planning step $t$, \algname samples $K$ initial states from the current belief $b_t$ and generates $K$ random seed sequences of length $H$ to form the root belief $b_{\mathrm{root}}$.
It then constructs a sparse belief tree rooted at $b_{\mathrm{root}}$ using multiple CPU threads (Fig.~\ref{fig:overview}(a)) and selects the root action with the highest lower bound $a_t^* = \arg\max_{a \in \mathcal{A}(b_{\mathrm{root}})} L(b_{\mathrm{root}}, a)$.
In our online planning loop, the robot immediately executes $a_t^*$, receives a real-world observation, performs a Bayesian belief update, and initiates the next planning step.
Search uses the vectorized step from Section~\ref{sec:vec_model}.

\paragraph{Multi-Threaded Root Node Expansion}
To expand the root node, CPU workers evaluate candidate root actions in parallel. For each candidate action, a worker applies the vectorized step to the root scenarios and groups nonterminal successors by observation into child belief nodes. Workers then draw these nodes from a shared queue to initialize their lower and upper bounds, balancing the workload across observation branches.  Traversal begins once all root children and their initial bounds are ready.

\paragraph{Multi-Threaded Tree Traversal}
Following HyP-DESPOT~\cite{cai2021hyp}, each worker independently traverses the tree from $b_{\mathrm{root}}$ to a leaf.
At each internal belief node $b$, the thread selects an action $a^*(b)$ via the partially observable UCT (PO-UCT) algorithm:
\begin{equation}
a^*(b) = \arg\max_{a \in \mathcal{A}(b)} \left[ U(b,a) + c_a \sqrt{\frac{\log(|\Phi_b| N(b))}{|\Phi_b| N(b,a)}} \right],
\label{eq:pucb}
\end{equation}
where $N(b)$ and $N(b,a)$ are visit counts, $\Phi_b$ is the scenario set at belief node $b$, and $c_a$ balances exploration.
Among observations from nonterminal scenarios under $a^*(b)$, the worker selects the child $b_{o^*}$ with the largest virtual-loss-adjusted weighted excess uncertainty (WEU):
\begin{equation}
o^* = \arg\max_o \bigl(E(b_o) - \zeta(b_o)\bigr),
\label{eq:weu}
\end{equation}
where $b_o$ is the child reached from $b$ via $(a^*(b), o)$, $E(b_o) = \epsilon(b_o) - W(b_o)\xi\epsilon(b_{\mathrm{root}})$ with bound gap $\epsilon(b) = U(b) - L(b)$, scenario weight $W(b_o)=|\Phi_{b_o}|/K$, and target gap ratio $\xi \in (0,1)$, and $\zeta(b_o)$ is the virtual loss discouraging concurrent exploration of the same branch.

\paragraph{Leaf Node Initialization}
At a leaf belief node $b$, the worker expands each action $a \in \mathcal{A}(b)$ by running a \emph{vectorized step} over $b$'s scenarios and partitioning nonterminal successors by observation into child nodes.
For each child $b'$, we initialize $U_0(b')$ using an admissible upper-bound heuristic and $L_0(b')$ via a \emph{vectorized rollout} under a history-conditioned default policy $\pi_0$.
Three optimizations accelerate this step:
\begin{enumerate}
    \item \emph{SoA reuse:} If an action leaves all state particles unchanged and produces no observation branching, the child belief node references its parent's belief SoA slice without copying.
    \item \emph{Bound caching:} We maintain a shared hash table mapping hashes of each node's search depth and scenario states (which also encode the history-dependent context required by $\pi_0$) to initial bound pairs $(L_0, U_0)$. Before initializing a new node's bounds, the worker queries the cache and reuses $(L_0,U_0)$ upon a hit, avoiding redundant rollouts.
    \item \emph{Vectorized rollout:} To compute the initial lower bound $L_0$ at a leaf node at depth $d$, \algname dynamically regroups belief SoAs and batches rollout nodes by action to maximize SIMD lane utilization (Fig.~\ref{fig:overview}(b)).
    The rollout starts at depth $h=d$ with the leaf as the only active node.
    At each depth $h$, the default policy $\pi_0$ selects an action for each active node based on its history.
    We batch the belief SoAs of nodes selecting the same action $a$ and advance their scenarios in one vectorized step.
    Within each originating node, we partition nonterminal successors by observation to form depth-$(h+1)$ nodes, each with its own belief SoA.
    This repeats until $h=H$ or no active nodes remain.
\end{enumerate}

\paragraph{Backup}
After expansion, the worker propagates the updated lower and upper bounds along the traversed path to $b_{\mathrm{root}}$ using DESPOT's backup operator~\cite{ye_despot_2017}.
This tightens the bounds and narrows the gap at nodes along the path.
The worker then releases its path reservations and starts a new trial from the root.

\paragraph{Termination}
Search terminates when the root bound gap $\epsilon(b_{\mathrm{root}})$ falls below a target threshold $\epsilon_{\mathrm{tol}}$ or the planning time budget $t_{\text{budget}}$ expires.
The search then returns the selected root action $a_t^*$.

\wideFigure[t!][0.98\textwidth]{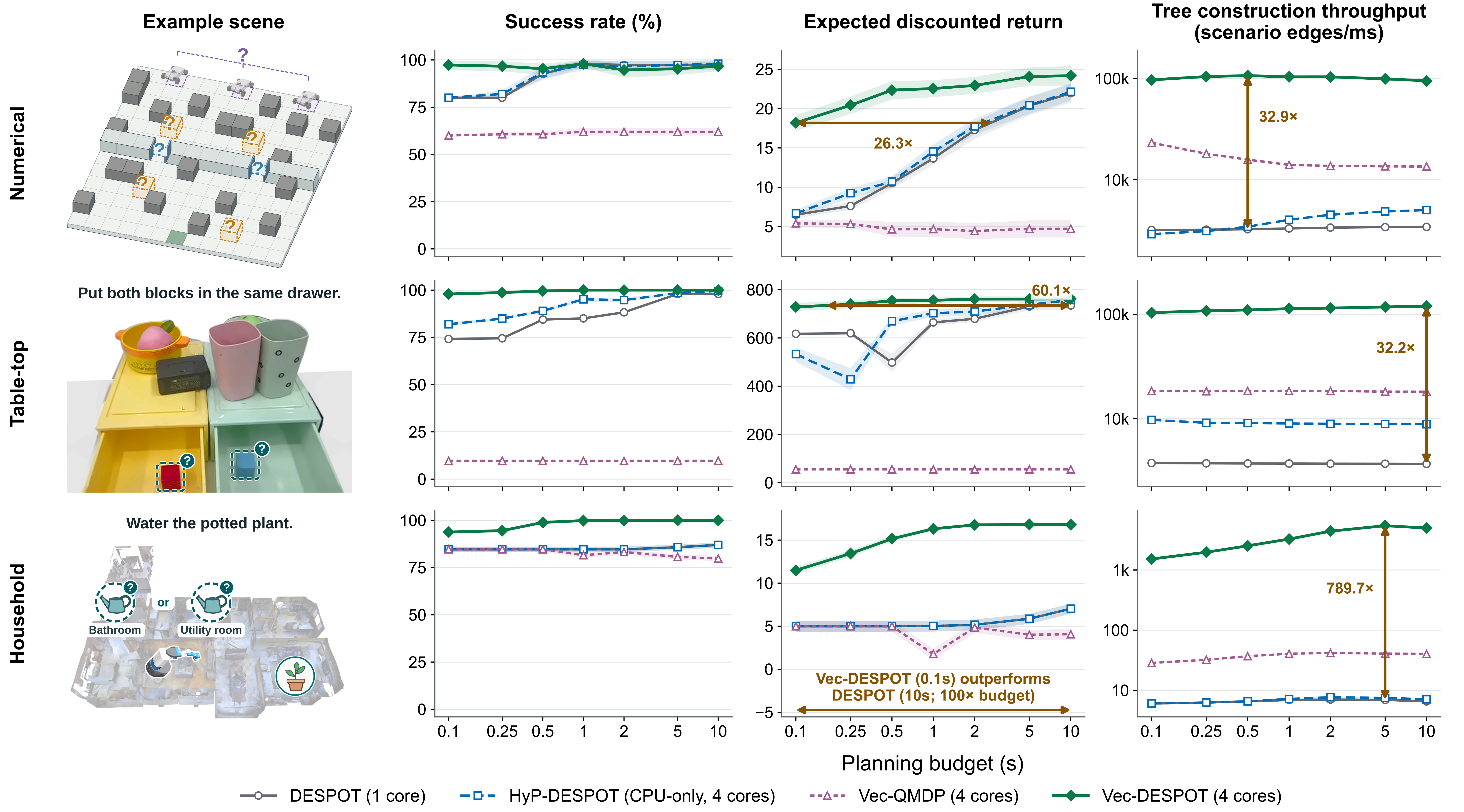}
{\textbf{Anytime closed-loop performance across planning budgets (0.1--10\,s).}
Rows show the three suites (\textbf{Numerical}, \textbf{Table-top}, \textbf{Household}); columns show an example scene, success rate, expected discounted return, and throughput (scenario edges/ms), with 95\% confidence intervals.
Annotations show matched-return time ratios and throughput speedups over sequential DESPOT.
}
{fig:main-result}

\section{Experiments}
\label{sec:experiments}

\subsection{Experimental Setup and Baselines}
\label{sec:exp-setup}

\paragraph{Benchmarks}
We evaluate \algname across three partially observable benchmark suites (Fig.~\ref{fig:main-result}, Col.~1):
\begin{itemize}
    \item \textbf{Numerical~\cite{cai2021hyp}:} Five tasks span three domains. In RockSample $(7,8)$, a rover uses noisy readings to select valuable rocks. In 2D navigation $(13,13)$, a robot reaches its goal through an open gate on a partially known map. In two-agent RockSample $(11,11)$, $(15,15)$, and $(20,20)$, two rovers coordinate exploration and sampling.
    \item \textbf{Table-top manipulation (Table-top):} 31 partially observable table-top tasks based on the real-world scene from~\cite{tang2026po}. The PO-PDDL domain is learned from real-world robot execution videos. 
    A large language model (LLM) generates each grounded PO-PDDL problem from the learned domain and a natural-language instruction for a long-horizon task. \algname solves the resulting symbolic POMDP online to coordinate manipulation and active perception.
    \item \textbf{Large-scale household tasks (Household):} 30 long-horizon tasks over house-scale scene graphs from~\cite{liu2026tgpo}. Given a handcrafted PO-PDDL domain, a house-scale scene graph with partial observability, and an abstract long-horizon task description, an LLM generates a grounded PO-PDDL problem. \algname plans over the grounded symbolic POMDP to balance early information gathering against downstream rework.
\end{itemize}

\paragraph{Evaluation Metrics}
We measure closed-loop planning quality and search efficiency using three metrics:
\begin{itemize}
    \item \emph{Success rate:} The percentage of closed-loop runs that satisfy the terminal goal test.
    \item \emph{Expected discounted return:} The cumulative discounted reward $\sum_t \gamma^t R(s_t,a_t,s_{t+1})$ averaged across evaluation runs, following Eq.~\eqref{eq:discounted_reward}.
    \item \emph{Tree construction throughput~\cite{jin2026vec}:} The number of scenario edges simulated per millisecond during tree search (scenario edges/ms), where each scenario edge corresponds to one determinized model step $G(s,a,\psi)$.
\end{itemize}

We summarize results by suite and report pointwise 95\% confidence intervals.

\paragraph{Baselines and Protocol}
We compare \algname (4 cores) against three CPU planners:
\begin{itemize}
    \item \textbf{DESPOT~\cite{ye_despot_2017} (1 core):} DESPOT searches a sparse belief tree constructed from sampled scenarios.
    \item \textbf{HyP-DESPOT~\cite{cai2021hyp} (CPU-only, 4 cores):} HyP-DESPOT combines multi-threaded tree search with GPU-accelerated rollouts. We used the CPU implementation because CUDA simulation models were unavailable for these tasks.
    \item \textbf{Vec-QMDP~\cite{jin2026vec} (4 cores):} Combines CPU multithreading with SIMD. Its QMDP approximation limits its ability to value future observations and plan active information gathering.
\end{itemize}
All planners run on Intel Xeon CPU Max~9462 processors with identical generative models, initial beliefs, action sets, and default policies.
Each planner executes 30 runs per task with $K=500$ scenarios per planning step across per-step planning budgets $t_{\text{budget}} \in \{0.1, 0.25, 0.5, 1, 2, 5, 10\}$\,s.

\subsection{Anytime Planning Performance Across Time Budgets}
\label{sec:exp-results}

Figure~\ref{fig:main-result} compares anytime planning performance.

\paragraph{Numerical}
At $0.1$\,s, \algname reaches $97.3\%$ success and earns roughly $2.8\times$ the discounted return of sequential DESPOT. Sequential DESPOT and HyP-DESPOT improve with longer budgets. \algname matches sequential DESPOT's return with about $1/26$ of the planning time. 
Vec-QMDP plateaus near $62\%$ success with no improvement in discounted return, reflecting the limitations of its full-observability assumption in tasks requiring repeated sensing.

\paragraph{Table-top}
Target objects are often occluded in closed containers (e.g., blocks in drawers, Fig.~\ref{fig:main-result}), requiring inspection before retrieval. \algname starts near $100\%$ success and earns roughly $1.18\times$ the discounted return of sequential DESPOT at the same $0.1$\,s budget. \algname matches sequential DESPOT's return with about $1/60$ of the time. Vec-QMDP stays near $9.7\%$ success, reflecting its limited ability to plan active perception.

\paragraph{Household}
At $0.1$\,s, \algname already reaches near-$100\%$ success, obtains approximately twice the discounted return of sequential DESPOT at the same budget, and exceeds DESPOT's return at $10$\,s.
In contrast, Vec-QMDP maintains around $80–85\%$ success but achieves substantially lower discounted return, with no consistent improvement as the planning budget increases. This highlights the importance of explicitly reasoning about future observations, particularly in long-horizon tasks where early information gathering can reduce downstream rework.

\paragraph{Search Throughput and Information Gathering}
\algname outperforms all baselines in throughput across budgets (Fig.~\ref{fig:main-result}).
At the highlighted budgets, it reaches peak throughput speedups of $32.9\times$, $32.2\times$, and $789.7\times$ over sequential DESPOT on Numerical, Table-top, and Household, respectively.
Compared with HyP-DESPOT under the same CPU core count, it achieves peak speedups of $33.7\times$, $13.4\times$, and $730.1\times$, respectively.
Higher throughput lets \algname evaluate more future beliefs, whereas Vec-QMDP outpaces DESPOT and HyP-DESPOT in throughput yet generally earns lower returns by ignoring future observations.

\section{Conclusion}
\label{sec:conclusion}

\algname brings vectorized belief-tree search to multicore CPUs by combining multi-threaded search, SIMD model simulation for numerical and symbolic domains, and vectorized leaf-node rollouts.
Across numerical, table-top, and household benchmarks, it achieves real-time closed-loop performance and outperforms strong parallel baselines, highlighting the value of observation-conditioned search when early information gathering guides later decisions.

A remaining limitation is that observation branching can produce small scenario groups with limited SIMD utilization.
Although our \emph{vectorized rollout} combines scenarios across belief nodes, it requires them to select the same action.
Future work could support heterogeneous actions across SIMD lanes, letting scenarios under different actions share a batch while preserving their originating nodes and histories.

\clearpage
\bibliographystyle{plainnat}
\bibliography{reference}

\clearpage
\onecolumn
\appendices

\end{document}